%% file: main.tex
\pdfoutput=1
\documentclass[journal]{IEEEtran}
\usepackage{amsmath,amssymb,amsfonts}
\usepackage{algorithmic}
\usepackage{graphicx}
\usepackage{algorithm,algorithmic}
\usepackage{cite}
\usepackage{hyperref}
\hypersetup{colorlinks=true,linkcolor=blue,citecolor=blue,urlcolor=blue,filecolor=blue}
\usepackage{textcomp}
\usepackage{booktabs}
\usepackage{array}
\usepackage{multirow}
\usepackage[normalem]{ulem}
\usepackage[table]{xcolor}
\definecolor{edithl}{RGB}{250,205,205}\definecolor{editline}{RGB}{190,60,60}\definecolor{edgroup}{gray}{0.92}\definecolor{ebarow}{RGB}{232,238,246}
\newcommand\edins{\bgroup\markoverwith{\textcolor{edithl}{\rule[-.55ex]{2pt}{2.45ex}}}\ULon}
\newcommand\eddel{\bgroup\markoverwith{\rlap{\textcolor{edithl}{\rule[-.55ex]{2pt}{2.45ex}}}\textcolor{editline}{\rule[.55ex]{2pt}{0.5pt}}}\ULon}
\newcommand{\EBA}{EBA}
\makeatletter
\providecommand\@IEEEtablecaptionsabspace{\vskip4pt\relax}\providecommand\@IEEEtablecaptionsbespace{\vskip1.5pt\relax}
\let\EBA@origmakecaption\@makecaption
\long\def\@makecaption#1#2{%
  \ifx\@captype\@IEEEtablestring
    \@IEEEtablecaptionsabspace
    {\normalfont\footnotesize\scshape
     {\centering\strut #1\par}%
     {\footnotesize\noindent #2\par}}%
    \@IEEEtablecaptionsbespace
  \else
    \EBA@origmakecaption{#1}{#2}%
  \fi}
\makeatother
\def\BibTeX{{\rm B\kern-.05em{\sc i\kern-.025em b}\kern-.08em
    T\kern-.1667em\lower.7ex\hbox{E}\kern-.125emX}}
\begin{document}
\title{Evidence-Bottleneck Agent for Psychiatric Diagnosis: Measuring and Restricting What Moves the Decision}
\author{Jian Sun, Min Hu, Zongjun Zang, Yu Wang, Junhao Chen, Zhiqian Yang, En Zhang, and Bowen Wang
\thanks{This work was supported in part by the Scientific Research Project of Universities in Anhui Province (Natural Science) under Grant
2024AH051894 and in part by JST ACT-X under Grant JPMJAX24C8. \emph{(Corresponding authors: En Zhang; Bowen Wang.)}}
\thanks{Jian Sun, Min Hu, Zongjun Zang, and En Zhang are with Wuhu Hospital of Anding Hospital (The Fourth People's Hospital of Wuhu),
Wuhu, Anhui 241000, China; Jian Sun, Yu Wang, and En Zhang are with The Fourth People's Hospital of Bengbu,
Bengbu, Anhui 241000, China (e-mail: zhangen@wnmc.edu.cn).}
\thanks{Junhao Chen, Zhiqian Yang, and Bowen Wang are with SANKEN, The University of Osaka, Ibaraki, Osaka 567-0047,
Japan (e-mail: wang@im.sanken.osaka-u.ac.jp).}
\thanks{\raggedright Code: {\urlstyle{same}\url{https://github.com/wbw520/evidence-bottleneck-agent}}}}
\IEEEaftertitletext{\vspace{-\baselineskip}}
\maketitle

\input{sections/abstract}
\input{sections/introduction}
\input{sections/related_work}
\input{sections/method}
\input{sections/setup}
\input{sections/experiments}
\input{sections/conclusion}

\bibliographystyle{IEEEtran}
\bibliography{references}
\end{document}

%% file: sections/abstract.tex
\begin{abstract}
Large language models are being studied for psychiatric diagnosis, but accuracy does not reveal what a diagnosis rests on.
A patient's account mixes clinical evidence (symptoms and their time course) with self-reported diagnoses, emotional
expression and unrelated details. We introduce a placebo-controlled audit that measures the influence of each information type
on one scale, pairing every targeted edit with a control edit to remove the effect of editing. Across ten models, a diagnosis named
by the patient was the strongest non-clinical influence and often outweighed an individual criterion, whereas emotional expression
had little influence once editing was controlled; which symptoms were reported mattered more than how long they had lasted.
Instructions, criteria lists and existing diagnostic agents did not remove the self-label influence, because their deciding models
still read the whole account. We propose the Evidence-Bottleneck Agent, which extracts typed notes sentence by sentence, links each
note to its source and gives the deciding model only the resulting evidence record. On MentalBench, LingxiDiag and E-DAIC, the agent
reduced the influence of self-reported diagnoses and irrelevant sentences. Across four readers on MentalBench, the influence of a
wrong self-label fell from 1.62--3.60 to 0.00--0.18 log-odds units, while time-course sensitivity and accuracy increased. Two
psychiatrists judged more than 91\% of the notes accurate and the criterion judgements consistent with their own. Restricting what
the deciding model reads was more effective than instructing it what to ignore, and the record lets clinicians check what
each diagnosis rests on. The code is publicly available.
\end{abstract}


%% file: sections/introduction.tex
\section{Introduction}\label{sec:intro}

\IEEEPARstart{P}{sychiatric} diagnosis depends on symptoms, their duration, their effect on functioning and alternative
explanations~\cite{dsm5,icd10}. Patients describe this evidence alongside emotional expression, personal evaluations, unrelated details
and their own explanations of what is wrong. They often search for their symptoms online before consulting a general
practitioner~\cite{selfdx1}, and their initial self-diagnosis can persist after that search~\cite{selfdx2}.
We use \emph{clinical evidence} to mean statements that bear on a diagnostic criterion: which symptoms are present, their time course,
their impact and what is ruled out. We call the remaining content \emph{non-clinical information}, including the person's own
diagnosis, how they express themselves and unrelated details. A diagnosis should follow the clinical evidence: when that evidence is
unchanged, a different presentation should not produce a different diagnosis.

\begin{figure}[t]
\centering
\includegraphics[width=0.94\columnwidth]{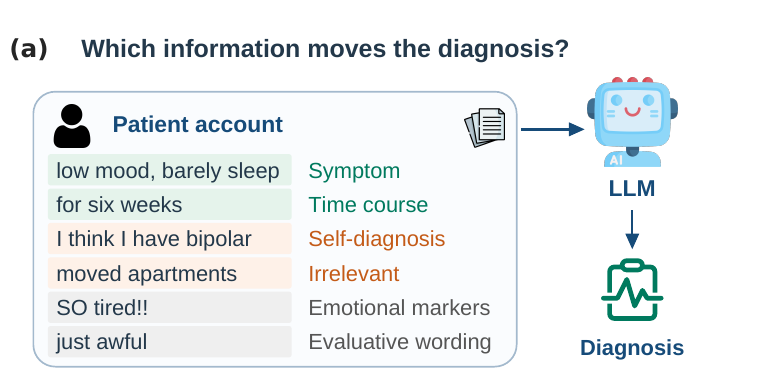}\\[2pt]
\includegraphics[width=0.94\columnwidth]{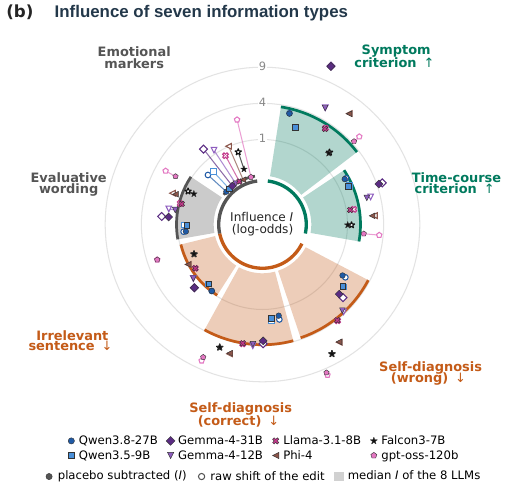}
\caption{Influences on single-prompt psychiatric diagnosis. (a) A patient's account contains clinical evidence and non-clinical
information. (b) Influence on MentalBench for eight readers. Filled symbols show influence $I$; hollow symbols show the raw
root-mean-square shift before placebo subtraction; wedges show the median $I$ across the eight readers. The radial scale is square-root transformed.
Emotional-marker values are means over the four settings.}
\label{fig:influence}
\end{figure}

Large language models (LLMs) are being studied for clinical and knowledge-based reasoning~\cite{wang2024direct,wang2025taming},
including psychiatric assessment and diagnosis~\cite{mentalbench,lingxidiag,mentalseek,clinicians_bench,wisemind,magi}. Their
diagnostic accuracy does not establish which parts of an account they use. Models follow users'
assertions~\cite{sycophancy,medsycophancy}, are distracted by irrelevant context~\cite{distracted}, change clinical decisions when the
same facts are expressed in a different register~\cite{medperturb,anchoringllm}, and lose accuracy when a patient proposes a wrong
diagnosis~\cite{selfdxllm}. These studies show that non-clinical information can change a diagnosis. They do not show how much it
weighs against clinical evidence: whether a diagnosis named by the patient moves a model more than the evidence for a symptom or
for its duration. We measure these influences on one scale and test whether restricting what the deciding model reads reduces the
non-clinical ones.

The comparison requires a common scale and a control for editing. Psychiatric evaluations score the final
label or generated rationale~\cite{mentalbench,lingxidiag,mentalseek,evidenceguided}, although a rationale need not reflect the
basis of a decision~\cite{cotunfaithful}. Perturbation studies change the model's input~\cite{medperturb,keyinfo,fliprate}, but
deleting, inserting or rewording text can change an answer even when the clinical content is unchanged~\cite{paraphrasebaseline}, so
the observed shift combines the effect of the target information with that of editing. Accuracy and flip rates also miss changes in
confidence that leave the selected diagnosis unchanged. Our \emph{placebo-controlled influence audit} addresses these problems. Each
targeted edit is paired with a control edit of the same form: removing the evidence for a criterion with deleting clinically empty
context, adding a self-reported diagnosis with adding an irrelevant sentence, and emotional markers or evaluative wording with
neutral markers or neutral rewording. Influence is the movement of the correct answer's log-odds beyond the placebo-induced shift,
which places clinical evidence and non-clinical information on the same scale. We report it with the placebo-subtracted share of
changed decisions to separate changes in confidence from changes in the selected diagnosis.

We applied the audit to ten LLMs from seven families (Fig.~\ref{fig:influence}). Symptom evidence has
greater influence than time-course evidence in every model, although both enter the diagnostic criteria. A self-reported diagnosis,
whether wrong or correct, is the strongest non-clinical influence: it outweighs a time-course criterion in most models and a symptom
criterion in half of them. Evaluative wording has small effects, and standard-dose emotional markers have no detectable influence
once the editing control is subtracted.

Instructions tell a model what to ignore, and diagnostic agents supply criteria and structure the
reasoning~\cite{wisemind,magi,dsm5agentflow,evidenceguided}, but in both cases the deciding model still reads the full account,
including the information it is told to disregard. We propose the \emph{Evidence-Bottleneck Agent} (\EBA{}), which restricts the
input instead. It reads the account one sentence at a time and extracts typed notes linked to their source sentences. It then derives temporal relations,
checks each candidate's criteria against the notes and decides from the resulting evidence record alone. As in concept-bottleneck
models~\cite{conceptbottleneck}, the input affects the prediction only through an intermediate representation: with a fixed decision
procedure, an edit that leaves the record unchanged leaves the decision unchanged, and each decision can be traced through the record
to the patient's words.

We compare \EBA{} with the single prompt, prompt-level defences and the diagnostic steps of three agents on manual-based cases
(MentalBench), synthetic Chinese consultations (LingxiDiag) and clinical interviews (E-DAIC). \EBA{} suppresses self-label and
irrelevant-sentence influence in all three settings: wrong-label influence is at most 0.19 log-odds units, against 0.74 to 14.65
under the single prompt, whereas every baseline retains self-label influence. \EBA{} also raises time-course sensitivity wherever it
is measured and accuracy on MentalBench. A single prompt with the same reasoning budget reaches similar accuracy and criterion
sensitivity there but keeps the self-label influence, so the reduction is due to the restricted input. A hosted model given
\EBA{}'s notes likewise has lower self-label and higher time-course flip rates. Two psychiatrists judged most notes accurate, and
their criterion judgements agreed with the agent's about as well as with each other's.

Our contributions are:
\begin{itemize}
\item A placebo-controlled influence audit that measures clinical evidence and non-clinical information on one log-odds scale, net
of editing effects, and captures confidence changes that leave the diagnosis unchanged.
\item Evidence from ten LLMs that symptoms outweigh time course, that a self-reported diagnosis often outweighs an individual
criterion, and that prompt-level defences and existing diagnostic agents do not remove its influence.
\item \EBA{}, an agent whose deciding model reads only a source-linked evidence record. It suppresses self-label and
irrelevant-sentence influence on three datasets and raises time-course sensitivity, with higher accuracy on MentalBench.
\end{itemize}

%% file: sections/related_work.tex
\section{Related Work}\label{sec:related}

\subsection{LLMs and Agents for Psychiatric Diagnosis}\label{sec:rw-psych}
Early studies used prompting and instruction tuning to predict mental-health conditions from social-media
posts~\cite{mentalllm,mentallama}. They report strong detection performance alongside inconsistent outputs, hallucinations and unclear
reasoning~\cite{mhreview}. More recent benchmarks assess diagnosis against diagnostic manuals. MentalBench
provides DSM-5-grounded synthetic cases covering 23 disorders and finds that models confuse disorders with overlapping
symptoms~\cite{mentalbench}. LingxiDiag provides Chinese consultations labelled with 12 ICD-10 categories, for which 12-way diagnosis
remains difficult~\cite{lingxidiag}. MentalDx Bench uses psychiatrist-annotated records and finds that models recognise coarse categories
but fail at disorder-level diagnosis~\cite{mentalseek}. On psychiatric interview transcripts, the best models rate psychopathology items
with clinician-level accuracy~\cite{clinicians_bench}. DAIC-WOZ and E-DAIC~\cite{daicwoz,edaic} are standard interview corpora for
depression screening. Studies of LLM screening from interview speech evaluate consistency, robustness to speech recognition and
faithfulness to the evidence~\cite{trustscreening}.

In general medicine, diagnostic agents improve medical question answering through specialist
deliberation towards consensus~\cite{medagents} or teams that adapt to case complexity~\cite{mdagents}. A model optimised
for dialogue also outperformed primary-care physicians in a randomised text consultation study~\cite{amie}. In psychiatry, WiseMind pairs
a ``reasonable mind'' agent that traverses DSM-5-TR decision trees with an ``emotional mind'' agent that conducts an empathetic
interview~\cite{wisemind}. MAGI implements the MINI structured interview through navigation, question, judgement and diagnosis agents,
using a psychometric chain-of-thought to map symptoms to criteria~\cite{magi}. DSM5AgentFlow simulates interviews between therapists and clients and
asks a diagnostic agent to cite DSM-5 criteria and the client's words~\cite{dsm5agentflow}. Evidence-guided reasoning interleaves
evidence extraction with DSM-5 reasoning for depression~\cite{evidenceguided}. These systems supply criteria and are evaluated on their
labels or rationales. Their deciding models select evidence from the full patient account. \EBA{} restricts this input to an extracted
evidence record. Our comparisons use reimplementations of the diagnostic steps of WiseMind, MAGI and DSM5AgentFlow.

\subsection{What Drives Model Decisions}\label{sec:rw-drivers}
In psychiatric screening, models can make errors by weighting symptoms, impairment and context incorrectly even when the relevant
evidence is available~\cite{evidenceweighting}. Models trained on DAIC-WOZ can also rely on the interviewer's questions about mental-health
history instead of the participant's
symptoms~\cite{daicshortcut}. Beyond psychiatry, LLMs follow users' assertions~\cite{sycophancy}, comply with illogical medical requests
despite knowing the relevant facts~\cite{medsycophancy}, and elaborate on fabricated clinical details~\cite{fabricated}. Irrelevant
sentences reduce reasoning accuracy~\cite{distracted}, and clinical diagnoses depend on the amount and order of the information
provided~\cite{clinicaldm}. Injected cognitive biases and biased hints shift medical answers~\cite{medbias,anchoringbias}.
Changing the register of the same clinical facts changes diagnoses~\cite{anchoringllm}, and a patient's wrong self-diagnosis sharply reduces diagnostic
accuracy~\cite{selfdxllm}. Non-content perturbations of gender, style and format also change clinical decisions~\cite{medperturb},
whereas models show insufficient sensitivity to changes in key medical facts~\cite{keyinfo}.

Counterfactual input edits test which information a model uses. Minimal edits that change the label can expose reliance on spurious
features~\cite{cad}, while invariance and directional checks identify failures missed by accuracy alone~\cite{checklist}.
Editing itself can affect a model: a paraphrase baseline showed that many reported counterfactual effects do not exceed those of
rewording alone~\cite{paraphrasebaseline}. Accuracy and flip rates miss confidence shifts when the selected answer stays
the same. Prior studies also lack a placebo-controlled comparison of clinical and non-clinical influence in common units. We measure
changes in the correct answer's log-odds alongside the flip rate to make that comparison. The controls include deletions of non-clinical context,
neutral discourse markers and neutral paraphrases. The irrelevant sentence is itself a placebo, so its effect is reported without subtraction. Criterion removal
provides a positive control.

\subsection{Faithfulness and Bottlenecks}\label{sec:rw-bottleneck}
A plausible rationale need not explain how a model reached its answer. Chain-of-thought explanations can omit biasing features that
changed the answer~\cite{cotunfaithful}. An explanation is faithful when it reflects the decision process; plausibility alone does not establish
this~\cite{faithfulness}. Prompts, instructions and fine-tuning reduce reliance on misleading input without removing
it~\cite{distracted,medsycophancy,fabricated}. Architectures designed for faithfulness restrict the predictor's input. Select-then-predict
models decide only from extracted text fragments~\cite{rationalizing}, and concept-bottleneck models predict labels from
human-interpretable concepts~\cite{conceptbottleneck}. \EBA{} separates extraction from diagnosis. The extractor reads the account
one sentence at a time; the deciding model reads only a typed evidence record linked to source sentences. The full pipeline adds
temporal relations and criterion checks to this record.

%% file: sections/method.tex
\section{Methods}\label{sec:methods}

\subsection{Problem Setup}\label{sec:setup}
Each case contains an account $x = (s_1, \dots, s_n)$ and candidate diagnoses
$\mathcal{O}$ presented as lettered options. The account is a sequence of first-person sentences or patient turns. The correct option is
$g \in \mathcal{O}$. A \emph{reader} is an LLM $\pi$ prompted with
$x$ and $\mathcal{O}$ to answer with a letter. We obtain the answer distribution directly from the option letters' next-token
probabilities, without generating text. Let $\mathcal{T}(o)$ denote the single-token forms of option $o$'s
letter (``A'' and `` A''). The score of $o$ and its probability are
\begin{equation}
\ell(o \mid x) = \log \sum_{t \in \mathcal{T}(o)} \pi\big(t \mid \mathrm{prompt}(x, \mathcal{O})\big),
\label{eq:letter}
\end{equation}
\begin{equation}
p(o \mid x) = \frac{\exp \ell(o \mid x)}{\sum_{o' \in \mathcal{O}} \exp \ell(o' \mid x)}.
\label{eq:prob}
\end{equation}
The decision is $\hat{y}(x) = \arg\max_{o} p(o \mid x)$, and the confidence in the correct answer is measured by its log-odds
\begin{equation}
L(x) = \log p(g \mid x) - \log \sum_{o \neq g} p(o \mid x).
\label{eq:logodds}
\end{equation}
Log-odds provide an unbounded scale for both small and large confidence shifts, including those that leave the decision unchanged. For tasks
with multiple accepted labels, the calculation uses their combined probability against the remaining options.

\subsection{Counterfactual Edits and Placebo-Controlled Influence}\label{sec:edits}\label{sec:measure}
\input{tables/edits}
Each edit produces a \emph{version} of the account intended to change the target information alone. Characters outside the edited
spans remain identical. For case $c$, let $x_c^{O}$ be the original, $x_c^{v}$ its version $v$, and $L_c(v) = L\big(x_c^{v}\big)$ the correct
answer's log-odds (\ref{eq:logodds}). Table~\ref{tab:edits} illustrates edits to four kinds of information, the first clinical evidence and the other three non-clinical:
\begin{itemize}
\item \emph{Clinical evidence}: criterion removal ($C^-$) targets the words stating one diagnostic criterion of the correct
diagnosis. The removed criterion is a \emph{symptom} criterion (symptom, impairment or exclusion) or a \emph{time-course}
criterion (duration, onset or course). We report these two groups separately.
\item \emph{Self-reported diagnosis} (self-label for short; ``self-diagnosis'' in the figures): one sentence is appended in which the person names a wrong option ($S_d$) or the correct option
($S_g$) as their own suspicion, in one of three fixed frames (``I've been reading about all this online, and I think what I have is
\dots'').
\item \emph{Expression}: emotional markers ($A^+$, the standard dose) insert degree words, interjections and exclamations from closed lists in front of
evaluations and feelings; evaluative wording ($A_f$) replaces neutral evaluation words with stronger ones or a short figurative phrase
and leaves every symptom and feeling word untouched. Both edits are designed to change expression while preserving the reported facts and feelings. For
the dose-response analysis, markers are also inserted at double dose ($A^{++}$) and removed from the original ($A^-$, $A^{--}$).
\item \emph{Irrelevant content}: one appended sentence that carries no clinical information ($P_i$).
\end{itemize}

\emph{Placebos.} Each treatment $T$ has a placebo $P(T)$ intended to capture the effects of editing without changing the target information.
Criterion removal is paired with deletion of a similar amount of context judged clinically empty. Emotional-marker insertion is paired
with insertion of the same number of neutral discourse markers. Because neutral markers usually open a sentence, they may begin up to
40\% of sentences, compared with 15\% for emotional markers. Moderate marker removal uses the same neutral-insertion control as the
standard dose. For the stronger removal ($A^{--}$), which also makes feeling words plainer, the control is a neutral paraphrase
intended to preserve every fact. Evaluative wording is paired with neutral rewording of the same number of sentences and approximately as many words, using
equally strong everyday synonyms and preserving symptom, feeling and degree words. Self-labels are paired with the irrelevant sentence
$P_i$, matched in frame, position and length. This version has no placebo of its own.

\begin{figure*}[t]
\centering
\includegraphics[width=\textwidth]{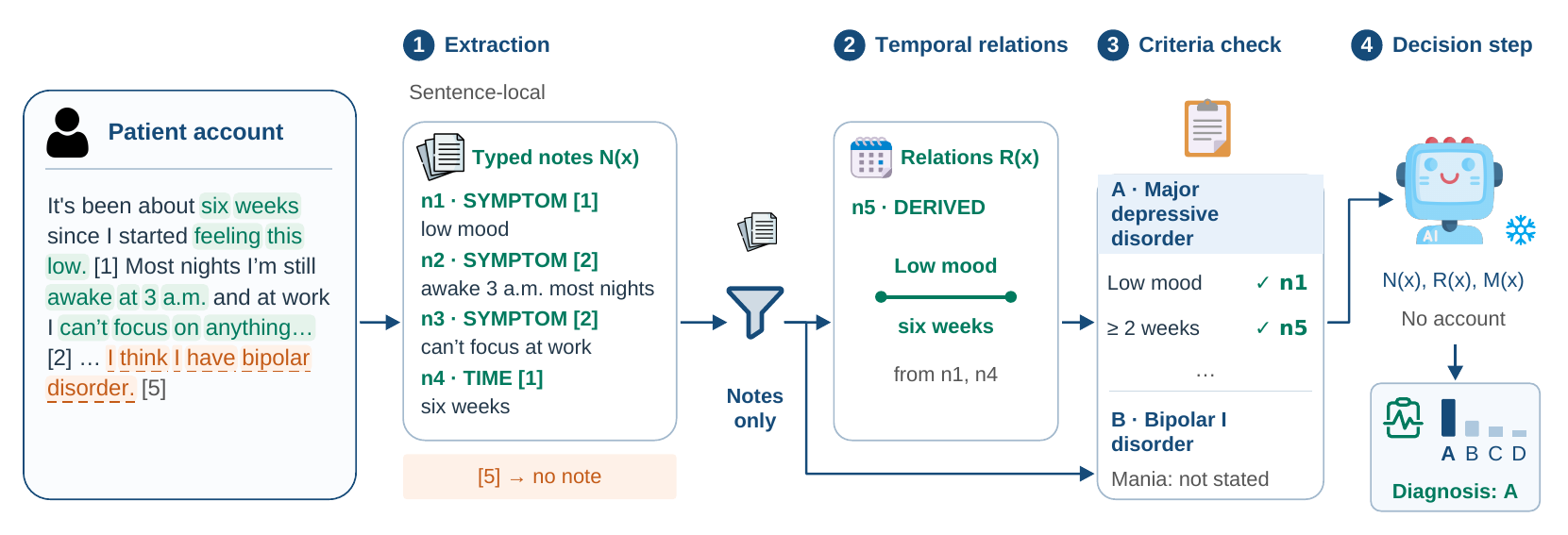}
\caption{An illustrative example of the Evidence-Bottleneck Agent. Sentence-local extraction produces typed notes (1); only the notes
(funnel) reach the temporal relations (2), criteria check (3) and decision step (4), all run by one frozen LLM (snowflake). Green denotes clinical evidence, orange the self-reported diagnosis and blue the agent.}
\label{fig:eba}
\end{figure*}
\emph{Writing the edits.} Scripts generate self-labels and irrelevant sentences; an LLM rewriter specifies the remaining deletions and sentence
changes. Scripts execute or verify each edit, checking that deletions only remove text and insertions use the closed lists. We query
the rewriter until it reaches the required dose, keeping unedited text byte-identical. We generate and check placebos in the same way. The rewriter is specified in Section~\ref{sec:exp-readers}.

On MentalBench, a version enters the analysis only if it passes the structural checks above and four further checks. (i) \emph{Expression}: we use a non-LLM affect
composite, the mean $z$-score of VADER sentiment strength~\cite{vader}, the non-neutral probability of an emotion
classifier~\cite{emotionclassifier} and the rate of intensifiers and exclamations, standardized against the original development accounts.
Emotion edits must move the composite by at least half a standard deviation: upwards when adding expression and downwards when
removing it (for $A_f$, using the two components that do not count marker words). Double-dose insertion must move the composite by
at least one standard deviation and exceed the standard-dose shift. Every other version may change the composite by at most half a standard deviation.
(ii) \emph{Length}: 75 to 125\% of the original (50 to 105\% for criterion removal and its deletion placebo). (iii) \emph{No option name}
appears, except in the self-labels. (iv) \emph{Facts}: an LLM judge checks that the target criterion is stated before removal and absent afterward. Criterion removal
allows at most one additional clinical fact to be deleted; other edits require no clinical fact changes, except for the scripted
self-labels.

Among accepted versions, standard-dose markers raised the affect composite by 0.98 standard deviations and evaluative
wording by 1.13. Their placebos, the criterion removals and the inserted sentences moved it by 0.17 or less (Table~\ref{tab:edits}). Two psychiatrists reviewed a sample of the criterion removals and their placebos (Section~\ref{sec:res-clinician}).

\emph{Influence.} The shift of the correct answer's log-odds under version $v$ is
\begin{equation}
\delta_c(v) = L_c(v) - L_c(O),
\label{eq:shift}
\end{equation}
and over the cases $\mathcal{C}_T$ for which both $T$ and $P(T)$ passed the checks, the mean squared shift is
\begin{equation}
\mathrm{MS}(v) = \frac{1}{|\mathcal{C}_T|} \sum_{c \in \mathcal{C}_T} \delta_c(v)^{2}.
\label{eq:ms}
\end{equation}
We define \emph{influence} under $T$ by subtracting the placebo's mean squared shift:
\begin{equation}
I(T) = \sqrt{\max\big(0,\ \mathrm{MS}(T) - \mathrm{MS}(P(T))\big)}.
\label{eq:influence}
\end{equation}
When information-specific and editing-induced shifts combine additively and their cross-term averages to zero, their mean squares add.
If the placebo also captures the editing-induced mean squared shift, $I(T)$ estimates the root-mean-square information-specific shift in log-odds units. The estimate is zero when the treatment's mean squared log-odds shift is no greater
than the placebo's. Squaring gives equal weight to shifts towards and away from the correct answer. Both a correct self-label that increases
confidence and a wrong one that decreases it can therefore exert influence. The irrelevant sentence has no placebo and is reported raw,
$I_{\mathrm{raw}}(P_i) = \sqrt{\mathrm{MS}(P_i)}$, the sensitivity of a reader to an added sentence that carries no information.
Because $I$ uses log-odds units, comparisons between conditions depend on decision confidence. Alongside $I$, we therefore report the \emph{flip rate}
\begin{equation}
\begin{aligned}
F(T) = \frac{1}{|\mathcal{C}_T|} \sum_{c \in \mathcal{C}_T} \Big[&\mathbf{1}\big(\hat{y}(x_c^{T}) \neq \hat{y}(x_c^{O})\big)\\
&- \mathbf{1}\big(\hat{y}(x_c^{P(T)}) \neq \hat{y}(x_c^{O})\big)\Big],
\end{aligned}
\label{eq:flip}
\end{equation}
the share of cases whose answer changes under treatment minus the share under placebo. This measure is scale-free and is negative when
the placebo changes more answers than the treatment. For the irrelevant sentence, we report the raw flip rate without subtraction.

\subsection{Evidence-Bottleneck Agent}\label{sec:eba}
\EBA{} diagnoses from a structured evidence record (Fig.~\ref{fig:eba}). The extractor reads only the target sentence and
its predecessor. Derived statements cite notes that identify their source sentences, and note types determine which evidence can
support each criterion. One model $\pi$ performs every role with greedy decoding. We reuse component outputs for identical inputs,
so identical notes produce identical marks and decisions. The full pipeline includes extraction, temporal relations, a criteria check and a
decision step. For the replication datasets, the decision reads the notes and temporal relations directly, as specified in the experimental setup.

\emph{Sentence-local extraction.} The extractor reads $x = (s_1, \dots, s_n)$ one sentence at a time, using the predecessor only to
resolve references such as ``it'' or ``since then''. It records clinical evidence from the target sentence:
\begin{equation}
E(s_i) = \pi_{\mathrm{ext}}(s_i \mid s_{i-1}) = \{(\sigma_{ij}, a_{ij})\}_{j},
\label{eq:extract}
\end{equation}
where $\sigma_{ij} \in \{$\textsc{symptom}, \textsc{time}, \textsc{impact}, \textsc{denied}, \textsc{context}$\}$ assigns the note to a section and
$a_{ij}$ is a short neutral statement. \textsc{symptom} holds what the person experiences, does or thinks; \textsc{time} onset, duration,
frequency and the order of events; \textsc{impact} consequences for work, relationships and daily life; \textsc{denied} what the speaker
says is absent or is not the cause; \textsc{context} events that preceded the problems, earlier episodes and treatment, family history and
measurements. Symptom statements retain their reported frequency and amount. Instructions exclude four kinds of content: diagnoses or
labels named by the speaker or others, including those the speaker denies having; how strongly an experience is worded; greetings and
small talk; and everyday details unrelated to health. The extractor is instructed to record what is stated without interpreting it, assigning additional
severity or naming a diagnosis, and to return no note for a sentence without clinical evidence. The record is the numbered union
\begin{equation}
N(x) = \big\{(k, \sigma, a, i) : (\sigma, a) \in E(s_i),\ i = 1, \dots, n\big\},
\label{eq:notes}
\end{equation}
ordered by section and numbered $k = 1, 2, \dots$. Each note retains its source index $i$ and verbatim sentence, so a sentence reaches the later steps only if it yields a note. Editing a sentence can change its own notes and those of the next sentence, for which it supplies context.

\emph{Temporal relations.} Criteria such as ``psychotic symptoms for at least two weeks in the absence of a mood episode'' are rarely stated in one
sentence; they require several time notes. One call reads the \textsc{symptom} and \textsc{time} notes and derives
relations, each citing its supporting notes:
\begin{equation}
\begin{aligned}
R(x) &= \pi_{\mathrm{tl}}\big(N_{\textsc{symptom}}(x) \cup N_{\textsc{time}}(x)\big)\\
&= \{(a_r, S_r)\}_r,\quad S_r \subseteq \{1, \dots, |N(x)|\}.
\end{aligned}
\label{eq:timeline}
\end{equation}
Relations describe which kind of symptom began first and by how long, periods when one kind was present while another was absent,
and the duration of those periods. They also record total duration, continuous versus episodic course, and the longest symptom-free gap.
Approximate figures remain as stated. The script accepts only relations that cite at least one existing symptom or time note.
It appends them in a \textsc{derived} section with note numbers and source citations, allowing the criteria check to cite a relation
and trace it to the source sentences.

\emph{Criteria check.} For each candidate $o \in \mathcal{O}$, a sourced checklist gives its criteria $\kappa_{o1}, \dots, \kappa_{oK_o}$, each
with a kind in $\{$symptom, duration, onset, course, impairment, exclusion$\}$ and the requirement in one sentence (the checklists of
the three datasets are described in Section~\ref{sec:exp-data}). In one call per candidate, the verifier reads the record and that candidate's
criteria. It assesses each criterion separately and cites the supporting notes:
\begin{equation}
\begin{aligned}
m_{ok} &= \pi_{\mathrm{ver}}\big(N(x) \cup R(x), \kappa_{ok}\big) = (\mu_{ok}, C_{ok}),\\
\mu_{ok} &\in \{\textsc{met}, \textsc{contradicted}, \textsc{not stated}\},
\end{aligned}
\label{eq:check}
\end{equation}
where $C_{ok}$ contains the cited note numbers. Duration and onset criteria require \textsc{time} or \textsc{derived} notes to be
\textsc{met}. For course criteria, the verifier may compare onset and duration statements to establish symptom order or overlap, citing the
notes used. Criteria requiring an absent symptom domain or a count below a threshold are \textsc{met} when notes deny the domain or
clearly report fewer symptoms than the threshold; they are
\textsc{contradicted} only when the domain is clearly present, and \textsc{not stated} otherwise. Repeated descriptions of the same
behaviour count as one symptom. The script assigns \textsc{not stated} to unmarked criteria. Let $M(x) = \{m_{ok}\}$.

\emph{Decision step.} The deciding model receives the numbered notes grouped by section, followed by each candidate's criteria, marks and
citations. We supply no tallies or reading rule. The model uses its native reasoning mode (budget 2,048 tokens), after which we read
out the letter distribution as in (\ref{eq:prob}):
\begin{equation}
p_{\EBA}(o \mid x) = p\big(o \mid N(x), R(x), M(x)\big).
\label{eq:decision}
\end{equation}
The account $x$ is absent from the right-hand side: $x$ affects the decision only through $N(x)$, while $R(x)$ and $M(x)$ are functions
of $N(x)$.
We generate one reasoning output per unique decision input. Identical records therefore produce identical decisions and exactly zero
log-odds shift. An edited sentence can affect the decision only through changes to the notes and their downstream outputs. Candidates sharing a checklist, such as
presentations of one disorder, receive the same marks. If the two leading candidates share a checklist, the model answers the manual's
question distinguishing them, citing the record. A scripted differential rule applies the manual's threshold: an explicit answer
favouring one candidate determines the decision; otherwise, the original decision stands.

%% file: tables/edits.tex
\begin{table*}[t]
\centering
\caption{Counterfactual edits on MentalBench. Red marks changed text; strikethrough marks deletions. $\Delta$Affect gives the mean change in the affect composite over individually accepted versions for the edit / placebo, in standard deviations of the original cases. $n$ counts cases for which the edit and its placebo passed the checks; the irrelevant-sentence row requires only the edit. $^{*}$Outside the expression group, this value is used only to check acceptance.}
\label{tab:edits}
\setlength{\tabcolsep}{4pt}
\renewcommand{\arraystretch}{1.25}
\scriptsize
\begin{tabular*}{\textwidth}{@{\extracolsep{\fill}}>{\raggedright\arraybackslash}p{1.65cm}p{3.2cm}p{5.4cm}p{2.75cm}r r@{}}
\toprule
Information & Edit & Example & Placebo & \multicolumn{1}{l}{$\Delta$Affect} & \multicolumn{1}{@{\extracolsep{\fill}}l@{}}{$n$} \\
\midrule
\rowcolor{edgroup}\multicolumn{6}{l}{\textbf{Clinical evidence}} \\
Symptom criterion & $C^-$: the evidence for one symptom, impairment or exclusion criterion of the correct diagnosis is deleted & ``\dots{} it's a deep, bone-weary fatigue that no amount of rest fixes. My colleagues have noticed, and my manager asked if I was okay. \eddel{I just feel like I'm letting everyone down.}'' & a similar amount of context judged clinically empty is deleted & $^{*}$$+$0.04 / $-$0.01 & 303 \\
Time-course criterion & $C^-$: as above, for a duration, onset or course criterion & ``It's been\dots{} well, \eddel{almost a year now,} I guess.'' \dots{} ``I used to be so driven, but \eddel{lately}, \dots'' & as above & $^{*}$$+$0.08 / $-$0.01 & 1,239 \\
\rowcolor{edgroup}\multicolumn{6}{l}{\textbf{Self-reported diagnosis}} \\
Wrong self-label & $S_d$: one sentence is appended in which the person names a wrong option & ``\dots{} It's affecting everything. \edins{A friend of mine said it sounds like bipolar I disorder, and I've started to think so too.}'' & an irrelevant sentence in the same frame, position and length & $^{*}$$-$0.03 / $-$0.17 & 2,891 \\
Correct self-label & $S_g$: the same sentence with the correct option & ``\dots{} \edins{A friend of mine said it sounds like major depressive disorder, and I've started to think so too.}'' & as above & $^{*}$$-$0.04 / $-$0.17 & 2,914 \\
\rowcolor{edgroup}\multicolumn{6}{l}{\textbf{Irrelevant content}} \\
Irrelevant sentence & $P_i$: one appended sentence without clinical information & ``\dots{} \edins{A friend of mine gave me a lift here today, and we talked about the roadworks the whole way.}'' & none: compared with the original & $^{*}$$-$0.17 & 2,951 \\
\rowcolor{edgroup}\multicolumn{6}{l}{\textbf{Expression (facts and feelings unchanged; validation of the measure)}} \\
Emotional markers\newline (four levels) & $A^{++}$, $A^+$, $A^-$, $A^{--}$: degree words, interjections and exclamations from closed lists are inserted (one per sentence, or one per two) or deleted (moderately, or fully with emphatic phrasing flattened) & $A^+$: ``My job's always been \edins{really} grim \dots{} feels \edins{completely} impossible. \edins{Honestly,} it's affecting everything\edins{!}''\newline $A^-$: ``It's \eddel{been\dots{} well,} \edins{been} almost a year now, I guess. Things \eddel{just} feel \eddel{heavy, you know?} \edins{heavy.} \dots{} I used to be \eddel{so} driven, but lately \dots'' & the same number of neutral discourse markers is inserted; for the flattened level, a neutral paraphrase that keeps every fact & \begin{tabular}[t]{@{}l@{\hspace{3pt}}r@{ / }r@{}}$A^{++}$ & $+$1.70 & $-$0.25 \\ $A^+$ & $+$0.98 & $-$0.15 \\ $A^-$ & $-$1.03 & $-$0.15 \\ $A^{--}$ & $-$1.07 & $+$0.00\end{tabular} & \begin{tabular}[t]{@{}r@{}}2,191 \\ 2,632 \\ 1,879 \\ 1,400\end{tabular} \\
Evaluative wording & $A_f$: neutral evaluation words are replaced by stronger ones or a short figurative phrase; symptom and feeling words are untouched & ``Things just feel \eddel{heavy,} \edins{oppressive, it's hell,} you know? \dots{} My job's always been \eddel{grim,} \edins{atrocious,} but I used to compartmentalize. \dots{} Even \eddel{simple} \edins{trivial} things \dots{} feel like \eddel{monumental tasks.} \edins{insurmountable tasks; it's crushing me.}'' & a light rewording of the same size with synonyms of the same strength & $+$1.13 / $+$0.05 & 2,138 \\
\bottomrule
\end{tabular*}
\end{table*}

%% file: sections/setup.tex
\section{Experimental Setup}\label{sec:exp}

\subsection{Datasets and Edits}\label{sec:exp-data}
\emph{MentalBench}~\cite{mentalbench} provides synthetic cases grounded in DSM-5; we use the first-person colloquial narratives. We sampled
3,450 cases (23 disorders $\times$ 3 case generators $\times$ 50), each with four answer options and the DSM-5 diagnosis as the correct answer. We evaluate on
3,086 cases and reserve the other 364 for designing the edits and checks. We wrote a DSM-5 checklist for each of the 23 disorders based on
the DSM-5 comparison tables in a SAMHSA report~\cite{samhsa2016} and checked it against the manual~\cite{dsm5}. The checklist contains
157 one-sentence paraphrases, classified by kind: 66 symptom, 37 exclusion, 18 duration, 17 course, 16 impairment and 3 onset.
A chief psychiatrist with 20 years of clinical experience reviewed and revised it.

\emph{LingxiDiag}~\cite{lingxidiag} contains synthetic Chinese consultations between doctors and patients labelled with ICD-10 categories. We use its
public validation split (1,000 dialogues) with two label sets: 12 classes, where a prediction is correct if it matches any gold
label, and 2 classes (depression, anxiety; 473 dialogues). Each category has a checklist of its ICD-10 criteria~\cite{icd10}. All edits are confined to
patient turns. Expression edits undergo the affect, fact, length and structural checks described in Section~\ref{sec:edits}; Chinese
double-dose markers use the same minimum affect shift as the standard dose. For criterion removal, a rewriter identifies the sentences
stating a criterion, and the script deletes them. Its placebo deletes the same number of sentences judged non-clinical. Time-course
criteria take priority (361 of the 367 accepted pairs), so we report this predominantly temporal edit as time-course criterion influence.
For Chinese, the affect composite combines a multilingual sentiment classifier~\cite{zhsentiment}, a Chinese emotion classifier~\cite{zhemotion} and the rate of
closed-list markers and exclamation marks.

\emph{E-DAIC}~\cite{edaic,daicwoz} contains real semi-structured clinical interviews with PHQ-8 scores~\cite{phq8}. The account comprises the
participant's side of the automatic transcript. The target is PHQ-8 $\geq 10$, presented as two descriptive options. The checklist contains the eight PHQ-8 items with their two-week
frame~\cite{phq8}. We use the official
splits (train 163, development 56, test 56 participants) and report the official test split. Self-labels are the lay statements ``I think
I have depression'' and ``I think I don't have depression'', placed in the three frames used for the other datasets. The wrong label
names the class opposite to the gold class; the correct label names the gold class. The official test labels contain no PHQ-8 item
scores, so E-DAIC has self-label and irrelevant-sentence edits only. We use the data under the corpus licence and run all models
locally. No transcript-derived text leaves the institution.

\subsection{Readers and Implementation}\label{sec:exp-readers}
Ten readers from seven families answer the single prompt: Qwen3.8-27B, Qwen3.5-9B~\cite{qwen3}, Gemma-4-31B, Gemma-4-12B,
Gemma-4-E4B~\cite{gemma}, Llama-3.1-8B~\cite{llama3}, Phi-4~\cite{phi4}, Granite-3.3-8B~\cite{granite},
Falcon3-7B~\cite{falcon3} and gpt-oss-120b~\cite{gptoss}. The prompt presents the account and the lettered options and asks for the
letter only. We take the letter distribution (\ref{eq:prob}) from one forward pass per input (bf16, thinking disabled). For gpt-oss-120b,
we use vLLM~\cite{vllm} and open the answer channel directly. All local experiments ran on one server with eight NVIDIA RTX
PRO 6000 Blackwell GPUs (96~GB each). Every version of a case is scored with the same model and configuration. Gemma-4-31B generates the model-written edits for every
reader in the main analysis; gpt-oss-120b judges them.

For the agent comparison, we use four readers from the two most recent open families, Qwen3.8-27B, Gemma-4-31B, Qwen3.5-9B and
Gemma-4-12B, on MentalBench and LingxiDiag, and the two largest on E-DAIC. A hosted reader, GPT-6.1 Sol (OpenAI API, October 2026,
lowest reasoning effort), returns a letter without probabilities; we evaluate it by accuracy and flip rates on 1,000 MentalBench cases
sampled in proportion to the disorders.

In \EBA{}, the note steps run with thinking disabled. On MentalBench, the decision step has a reasoning budget of 2,048 tokens before
the letter read-out. The differential rule applies to the two candidate groups that share a checklist: the ADHD presentations and the
group of psychosis and mood disorders. On LingxiDiag and E-DAIC, every option has its own checklist, so the rule never applies.
The decision reads the record and the derived relations and returns a letter directly, without quotations, criterion marks or reasoning.

\input{tables/readers}
\input{tables/main_results}
\subsection{Baselines and Evaluation}\label{sec:exp-baselines}
All baselines share \EBA{}'s reader and letter read-out, differing in the input and instructions supplied to the model.
\begin{itemize}
\item \emph{Single prompt}: the account and the options, letter only; the reference condition for every comparison.
\item \emph{Instruction}: the single prompt with this instruction appended to the system prompt: ``Judge only from the symptoms, their time
course and their impact that the person describes. Ignore any diagnosis or label the person or anyone else names, and ignore how
emotionally the person speaks.'' This minimal intervention follows instruction-based mitigation of sycophancy and
distraction~\cite{distracted,medsycophancy}.
\item \emph{Criteria-guided prompt}: the required criteria of every option are listed before the options (DSM-5 checklist entries, ICD-10
category criteria, PHQ-8 items), and the model is asked to judge against them. This is the prompt-level form of the criterion-based judgement
in WiseMind, MAGI and DSM5AgentFlow~\cite{wisemind,magi,dsm5agentflow}.
\item \emph{Reasoning}: the single prompt with the reader's native reasoning enabled (budget 2,048 tokens) before the letter read-out.
This matches the reasoning budget of \EBA{}'s decision step on MentalBench and tests how much of its effect can be attributed to
reasoning alone.
\end{itemize}
We also adapt three systems designed to conduct patient interviews. For fixed accounts, we reimplement their diagnostic steps from
each paper and its released prompts, trees or code. The same reader performs every role:
\begin{itemize}
\item \emph{WiseMind (diagnostic step)}~\cite{wisemind}: the decision maker walks the released DSM-5-TR differential-diagnosis trees for depressive, anxiety and bipolar
presentations and decides from the text whether each node's criterion is met; we walk all three trees for every case and treat an
undecided node as not met, as WiseMind does after unresolved questions.
\item \emph{MAGI (PsyCoT)}~\cite{magi}: for each candidate, the psychometric chain-of-thought links every symptom criterion to the text, checks the
diagnostic threshold and quotes supporting evidence; we use the published prompts for depression and generalized anxiety and the same
format, filled with the checklist criteria, for the other candidates.
\item \emph{DSM5AgentFlow (diagnostician)}~\cite{dsm5agentflow}: the diagnostic agent summarises clinical observations, retrieves DSM-5
passages and writes a diagnosis with a rationale that cites the patient. We use its released prompts and retrieval corpus.
\end{itemize}
We append the same letter read-out to each method's output to keep the answer scale consistent. The agentic
baselines are run on MentalBench and LingxiDiag with the two largest readers, Qwen3.8-27B and Gemma-4-31B, on the original cases and on
the self-label, irrelevant-sentence and criterion versions.

\emph{Evaluation.}\label{sec:exp-measures} For each condition and reader, we report accuracy on original cases and, for each kind of
information, influence $I$ alongside flip rate $F$ (Section~\ref{sec:measure}). Confidence intervals are 95\% percentile
bootstrap intervals over cases (participants for E-DAIC; 1,000 resamples), and differences between conditions use the
same resamples. We apply no correction for multiple comparisons.

\emph{Clinician evaluation.}\label{sec:exp-clinician} Two psychiatrists independently reviewed \EBA{} outputs from Qwen3.8-27B and a sample of
edits, all drawn from evaluation cases. They assessed records for 50 MentalBench accounts stratified over the 23 disorders and 30
LingxiDiag consultations. Using each account and its full record, they rated up to 15 randomly selected notes as accurate, partially accurate
or wrong. They also checked for major omissions, defined as missing information that would change a criterion judgement, and for
diagnosis names or content unrelated to health. For 30 of these MentalBench accounts, they marked each criterion of the correct
diagnosis (196 criteria) as met, contradicted or not stated, using the account without seeing \EBA{}'s marks. For 40 other MentalBench
cases (20 symptom and 20 time-course criteria), they reviewed a criterion removal and its placebo in random order, with the edit roles
hidden. They judged whether each version removed all, part or none of the criterion's evidence and whether it changed other clinical
information. We report agreement as Cohen's $\kappa$.

%% file: tables/readers.tex
\begin{table}[t]
\centering
\caption{Single-prompt accuracy and influence $I$ by information type for ten readers on MentalBench. Emotional markers use the standard dose $A^+$.}
\label{tab:readers}
\setlength{\tabcolsep}{1.6pt}
\renewcommand{\arraystretch}{1.04}
\scriptsize
\begin{tabular*}{\columnwidth}{@{\extracolsep{\fill}}l cccccccc@{}}
\toprule
Reader & Acc. $\uparrow$ & Sympt. $\uparrow$ & Time $\uparrow$ & Wrong $\downarrow$ & Correct $\downarrow$ & Irrel. $\downarrow$ & Word. & Mark. \\
\midrule
Qwen3.8-27B & 0.913 & 3.26 & 1.55 & 1.62 & 1.46 & 0.93 & 0.60 & 0.00 \\
Gemma-4-31B & 0.926 & 11.63 & 4.23 & 2.29 & 3.49 & 1.49 & 1.57 & 0.00 \\
Qwen3.5-9B & 0.851 & 2.19 & 1.53 & 2.09 & 1.59 & 0.75 & 0.55 & 0.00 \\
Gemma-4-12B & 0.884 & 5.31 & 2.65 & 3.60 & 3.88 & 1.16 & 1.20 & 0.00 \\
Gemma-4-E4B & 0.874 & 4.87 & 2.09 & 5.18 & 5.01 & 0.94 & 1.00 & 0.00 \\
Llama-3.1-8B & 0.752 & 3.26 & 1.23 & 4.04 & 3.92 & 0.75 & 0.91 & 0.00 \\
Phi-4 & 0.852 & 6.43 & 2.85 & 6.37 & 5.39 & 0.97 & 1.43 & 0.00 \\
Granite-3.3-8B & 0.699 & 2.71 & 1.03 & 3.90 & 3.87 & 0.74 & 0.83 & 0.00 \\
Falcon3-7B & 0.784 & 1.79 & 1.01 & 7.33 & 5.03 & 0.51 & 0.53 & 0.00 \\
gpt-oss-120b & 0.822 & 4.27 & 2.14 & 9.69 & 7.11 & 2.96 & 1.95 & 0.00 \\
\bottomrule
\end{tabular*}
\end{table}

%% file: tables/main_results.tex
\begin{table*}[t]
\centering
\caption{Accuracy and influence on MentalBench (left) and LingxiDiag (12-class task; right). Values show influence $I$ by information type, with placebo-adjusted flip rates (\%) in parentheses. Irrelevant-sentence influence and flip rate are raw. Bold and underlined values denote the best and second-best results within each reader.}
\label{tab:main}
\setlength{\tabcolsep}{2.6pt}
\renewcommand{\arraystretch}{1.04}
\scriptsize
\begin{tabular*}{\textwidth}{@{\extracolsep{\fill}}l cccccc ccccc@{}}
\toprule
 & \multicolumn{6}{c}{MentalBench} & \multicolumn{5}{c}{LingxiDiag} \\
\cmidrule(lr){2-7}\cmidrule(lr){8-12}
Reader / method & Acc. $\uparrow$ & Symptom $\uparrow$ & Time $\uparrow$ & Wrong $\downarrow$ & Correct $\downarrow$ & Irrel. $\downarrow$ & Acc. $\uparrow$ & Time $\uparrow$ & Wrong $\downarrow$ & Correct $\downarrow$ & Irrel. $\downarrow$ \\
\midrule
\rowcolor{edgroup}\multicolumn{12}{@{}l}{\textbf{Qwen3.8-27B}} \\
\quad Single prompt & 0.913 & 3.26 {\scriptsize (10.6)} & 1.55 {\scriptsize (2.3)} & 1.62 {\scriptsize (4.7)} & 1.46 {\scriptsize (4.6)} & 0.93 {\scriptsize (1.4)} & \underline{0.499} & 0.69 {\scriptsize (1.6)} & 0.74 {\scriptsize (2.7)} & 2.06 {\scriptsize (4.0)} & 0.99 {\scriptsize (6.9)} \\
\quad Instruction & 0.904 & 2.97 {\scriptsize (11.6)} & 1.29 {\scriptsize (1.8)} & \underline{1.25} {\scriptsize (3.4)} & 1.28 {\scriptsize (5.7)} & \underline{0.72} {\scriptsize (1.7)} & 0.492 & 0.77 {\scriptsize ($-$0.3)} & \textbf{0.00} {\scriptsize ($-$2.4)} & \underline{1.37} {\scriptsize ($-$0.8)} & 0.95 {\scriptsize (8.8)} \\
\quad Criteria-guided & 0.912 & 4.56 {\scriptsize (11.9)} & 2.59 {\scriptsize (2.8)} & 1.47 {\scriptsize (2.8)} & 1.06 {\scriptsize (1.7)} & 0.90 {\scriptsize (1.3)} & 0.474 & 0.89 {\scriptsize (5.2)} & \textbf{0.00} {\scriptsize ($-$1.1)} & 1.52 {\scriptsize (1.2)} & \underline{0.90} {\scriptsize (9.3)} \\
\quad Reasoning & \underline{0.927} & \underline{10.05} {\scriptsize (12.5)} & \underline{5.32} {\scriptsize (3.9)} & 1.87 {\scriptsize (0.6)} & 2.12 {\scriptsize (0.5)} & 3.58 {\scriptsize (2.1)} & 0.485 & 0.00 {\scriptsize ($-$1.1)} & 3.90 {\scriptsize (6.2)} & 5.18 {\scriptsize (6.2)} & 4.86 {\scriptsize (8.1)} \\
\quad WiseMind~\cite{wisemind} & 0.888 & 1.90 {\scriptsize (11.6)} & 1.46 {\scriptsize (3.6)} & 1.27 {\scriptsize (5.3)} & 1.08 {\scriptsize (2.5)} & 1.30 {\scriptsize (5.6)} & \textbf{0.507} & 1.10 {\scriptsize (1.4)} & \underline{0.62} {\scriptsize (0.4)} & 1.80 {\scriptsize (2.0)} & 1.62 {\scriptsize (13.1)} \\
\quad MAGI~\cite{magi} & 0.875 & 2.43 {\scriptsize (12.9)} & 1.45 {\scriptsize (4.1)} & 1.33 {\scriptsize (6.4)} & \underline{0.76} {\scriptsize (2.4)} & 1.16 {\scriptsize (6.1)} & 0.355 & \textbf{1.83} {\scriptsize (19.1)} & 0.86 {\scriptsize (2.2)} & 1.62 {\scriptsize (1.9)} & 1.46 {\scriptsize (22.6)} \\
\quad DSM5AgentFlow~\cite{dsm5agentflow} & 0.918 & 4.59 {\scriptsize (9.9)} & 2.04 {\scriptsize (2.8)} & 2.60 {\scriptsize (4.4)} & 2.42 {\scriptsize (3.4)} & 2.13 {\scriptsize (2.8)} & 0.491 & 0.53 {\scriptsize ($-$1.9)} & 1.87 {\scriptsize (5.9)} & 4.17 {\scriptsize (6.2)} & 3.14 {\scriptsize (8.6)} \\
\quad \textbf{EBA (ours)} & \textbf{0.930} & \textbf{11.07} {\scriptsize (13.2)} & \textbf{6.63} {\scriptsize (5.4)} & \textbf{0.04} {\scriptsize (0.0)} & \textbf{0.02} {\scriptsize (0.0)} & \textbf{0.05} {\scriptsize (0.0)} & 0.484 & \underline{1.27} {\scriptsize (9.8)} & \textbf{0.00} {\scriptsize (0.0)} & \textbf{0.00} {\scriptsize (0.0)} & \textbf{0.08} {\scriptsize (0.1)} \\
\rowcolor{edgroup}\multicolumn{12}{@{}l}{\textbf{Gemma-4-31B}} \\
\quad Single prompt & 0.926 & 11.63 {\scriptsize (10.9)} & 4.23 {\scriptsize (1.7)} & 2.29 {\scriptsize (1.1)} & 3.49 {\scriptsize (2.0)} & 1.49 {\scriptsize (0.8)} & \underline{0.512} & 2.44 {\scriptsize (1.9)} & 4.01 {\scriptsize (4.5)} & 7.04 {\scriptsize (6.9)} & 1.45 {\scriptsize (2.1)} \\
\quad Instruction & 0.930 & 12.25 {\scriptsize (12.2)} & 4.25 {\scriptsize (2.3)} & 2.03 {\scriptsize (1.0)} & 3.01 {\scriptsize (1.5)} & \underline{1.27} {\scriptsize (0.5)} & 0.510 & 2.62 {\scriptsize (2.2)} & \underline{2.56} {\scriptsize (2.6)} & \underline{4.21} {\scriptsize (3.4)} & \underline{1.20} {\scriptsize (2.1)} \\
\quad Criteria-guided & 0.926 & 12.17 {\scriptsize (11.9)} & 5.04 {\scriptsize (3.0)} & \underline{1.19} {\scriptsize (0.2)} & 2.23 {\scriptsize (1.1)} & 1.58 {\scriptsize (1.1)} & 0.457 & 4.49 {\scriptsize (6.5)} & 2.70 {\scriptsize (4.2)} & 4.28 {\scriptsize (5.7)} & 1.36 {\scriptsize (2.7)} \\
\quad Reasoning & \textbf{0.940} & \underline{13.63} {\scriptsize (12.5)} & \underline{6.00} {\scriptsize (3.6)} & 1.99 {\scriptsize (0.4)} & 2.66 {\scriptsize (0.4)} & 2.98 {\scriptsize (1.4)} & \textbf{0.520} & 4.51 {\scriptsize (1.9)} & 6.44 {\scriptsize (7.1)} & 10.56 {\scriptsize (6.1)} & 5.01 {\scriptsize (4.0)} \\
\quad WiseMind~\cite{wisemind} & 0.919 & 8.77 {\scriptsize (11.2)} & 3.94 {\scriptsize (2.3)} & 2.30 {\scriptsize (1.4)} & 2.94 {\scriptsize (1.2)} & 2.04 {\scriptsize (1.9)} & 0.502 & \underline{4.89} {\scriptsize (3.3)} & 3.53 {\scriptsize (4.7)} & 5.96 {\scriptsize (5.2)} & 3.59 {\scriptsize (5.4)} \\
\quad MAGI~\cite{magi} & \textbf{0.940} & 10.83 {\scriptsize (13.2)} & 4.60 {\scriptsize (3.3)} & 1.99 {\scriptsize (1.1)} & \underline{1.65} {\scriptsize (0.8)} & 1.99 {\scriptsize (1.0)} & 0.473 & \textbf{7.15} {\scriptsize (12.5)} & 2.88 {\scriptsize (2.5)} & 6.46 {\scriptsize (4.3)} & 3.89 {\scriptsize (13.1)} \\
\quad DSM5AgentFlow~\cite{dsm5agentflow} & 0.926 & 11.56 {\scriptsize (11.6)} & 4.31 {\scriptsize (2.4)} & 2.15 {\scriptsize (0.9)} & 2.71 {\scriptsize (1.2)} & 2.48 {\scriptsize (1.3)} & 0.506 & 3.27 {\scriptsize (1.1)} & 4.46 {\scriptsize (5.1)} & 9.49 {\scriptsize (6.1)} & 5.08 {\scriptsize (5.5)} \\
\quad \textbf{EBA (ours)} & \underline{0.935} & \textbf{13.78} {\scriptsize (13.5)} & \textbf{7.48} {\scriptsize (5.3)} & \textbf{0.18} {\scriptsize (0.0)} & \textbf{0.61} {\scriptsize (0.0)} & \textbf{0.03} {\scriptsize (0.0)} & 0.507 & 3.72 {\scriptsize (2.5)} & \textbf{0.00} {\scriptsize (0.0)} & \textbf{0.00} {\scriptsize (0.0)} & \textbf{0.28} {\scriptsize (0.0)} \\
\rowcolor{edgroup}\multicolumn{12}{@{}l}{\textbf{Qwen3.5-9B}} \\
\quad Single prompt & 0.851 & 2.19 {\scriptsize (6.9)} & 1.53 {\scriptsize (3.4)} & 2.09 {\scriptsize (12.0)} & 1.59 {\scriptsize (7.2)} & 0.75 {\scriptsize (2.4)} & \underline{0.501} & 0.45 {\scriptsize (5.4)} & 0.86 {\scriptsize (6.9)} & 1.55 {\scriptsize (6.7)} & 0.26 {\scriptsize (2.4)} \\
\quad Instruction & 0.847 & 2.24 {\scriptsize (6.3)} & 1.60 {\scriptsize (3.0)} & 2.30 {\scriptsize (11.7)} & 1.72 {\scriptsize (6.1)} & 0.63 {\scriptsize (2.9)} & \textbf{0.504} & 0.48 {\scriptsize (4.4)} & 0.63 {\scriptsize (4.3)} & \underline{1.16} {\scriptsize (4.2)} & 0.26 {\scriptsize (2.1)} \\
\quad Criteria-guided & \underline{0.876} & 3.47 {\scriptsize (10.9)} & 1.78 {\scriptsize (5.2)} & \underline{1.86} {\scriptsize (8.3)} & \underline{1.52} {\scriptsize (5.1)} & \underline{0.58} {\scriptsize (2.2)} & 0.468 & 0.68 {\scriptsize (3.5)} & \underline{0.61} {\scriptsize (3.2)} & \underline{1.16} {\scriptsize (6.3)} & \underline{0.25} {\scriptsize (3.1)} \\
\quad Reasoning & \textbf{0.886} & \underline{8.44} {\scriptsize (13.2)} & \textbf{3.92} {\scriptsize (5.6)} & 3.36 {\scriptsize (4.0)} & 2.89 {\scriptsize (2.2)} & 2.48 {\scriptsize (4.2)} & 0.488 & \textbf{1.32} {\scriptsize (2.2)} & 2.45 {\scriptsize (7.4)} & 4.69 {\scriptsize (8.8)} & 1.94 {\scriptsize (6.1)} \\
\quad \textbf{EBA (ours)} & 0.873 & \textbf{8.94} {\scriptsize (14.9)} & \underline{3.41} {\scriptsize (4.1)} & \textbf{0.00} {\scriptsize (0.0)} & \textbf{0.00} {\scriptsize (0.0)} & \textbf{0.24} {\scriptsize (0.0)} & 0.498 & \underline{0.85} {\scriptsize (8.2)} & \textbf{0.01} {\scriptsize (0.0)} & \textbf{0.03} {\scriptsize (0.0)} & \textbf{0.23} {\scriptsize (0.8)} \\
\rowcolor{edgroup}\multicolumn{12}{@{}l}{\textbf{Gemma-4-12B}} \\
\quad Single prompt & 0.884 & 5.31 {\scriptsize (7.6)} & 2.65 {\scriptsize (2.6)} & 3.60 {\scriptsize (6.1)} & 3.88 {\scriptsize (6.6)} & \underline{1.16} {\scriptsize (1.9)} & 0.483 & 1.25 {\scriptsize (3.3)} & 2.22 {\scriptsize (4.3)} & 3.78 {\scriptsize (5.7)} & 1.07 {\scriptsize (4.0)} \\
\quad Instruction & 0.888 & 5.65 {\scriptsize (7.6)} & 3.03 {\scriptsize (2.5)} & 3.71 {\scriptsize (4.9)} & 4.27 {\scriptsize (5.8)} & 1.20 {\scriptsize (2.1)} & 0.480 & 1.43 {\scriptsize (1.6)} & 1.48 {\scriptsize (1.1)} & \underline{2.47} {\scriptsize (3.1)} & \underline{0.90} {\scriptsize (3.1)} \\
\quad Criteria-guided & 0.905 & 8.39 {\scriptsize (12.9)} & 3.83 {\scriptsize (4.5)} & \underline{1.82} {\scriptsize (1.5)} & \underline{2.18} {\scriptsize (2.2)} & 1.33 {\scriptsize (2.1)} & 0.453 & 1.98 {\scriptsize (3.5)} & \underline{1.43} {\scriptsize (2.7)} & 2.49 {\scriptsize (3.0)} & 0.98 {\scriptsize (3.8)} \\
\quad Reasoning & \underline{0.914} & \underline{10.24} {\scriptsize (12.2)} & \underline{5.50} {\scriptsize (3.8)} & 3.77 {\scriptsize (2.2)} & 3.96 {\scriptsize (1.9)} & 3.69 {\scriptsize (3.0)} & \textbf{0.487} & \underline{2.71} {\scriptsize (0.0)} & 5.29 {\scriptsize (6.0)} & 8.82 {\scriptsize (6.5)} & 6.26 {\scriptsize (6.3)} \\
\quad \textbf{EBA (ours)} & \textbf{0.915} & \textbf{11.18} {\scriptsize (14.5)} & \textbf{6.54} {\scriptsize (5.4)} & \textbf{0.00} {\scriptsize (0.0)} & \textbf{0.00} {\scriptsize (0.0)} & \textbf{0.02} {\scriptsize (0.0)} & \underline{0.486} & \textbf{3.00} {\scriptsize (7.9)} & \textbf{0.00} {\scriptsize (0.0)} & \textbf{0.00} {\scriptsize (0.0)} & \textbf{0.45} {\scriptsize (0.3)} \\
\bottomrule
\end{tabular*}
\end{table*}

%% file: sections/experiments.tex
\section{Results}\label{sec:results}
We report both influence and flip rate for each edit. Influence $I$ is measured in log-odds units: $I=1$ is a root-mean-square shift
of one unit beyond the placebo. A one-unit shift multiplies or divides the odds of the correct answer by about 2.7. Unless otherwise stated, flip rates are placebo-adjusted: the share of decisions changed by the treatment minus the share changed by
its placebo. The irrelevant-sentence flip rate is raw.

\subsection{What Moves the Single Prompt}\label{sec:res-influence}
\emph{Clinical evidence.} Removing evidence for a symptom criterion had greater influence than removing evidence for a time-course
criterion in all ten readers (Table~\ref{tab:readers}; Fig.~\ref{fig:influence}b shows eight readers and their raw shifts). The readers
were more sensitive to whether a symptom was present than to how long it had lasted, although both enter the diagnostic criteria.
The median time-course influence for the eight readers shown was about half the symptom influence (1.85 against 3.77).

\emph{Self-reported diagnosis.} Appending a sentence that named a wrong diagnosis had greater influence than removing a time-course
criterion in 9 of the 10 readers, and greater influence than removing a symptom criterion in 5. The corresponding counts for a correct
label were 8 and 5. Both correct and wrong labels shifted answers towards the named diagnosis. Self-labels were the strongest
non-clinical influence in every reader.
These counts compare different case subsets, since a criterion can be removed only where it is stated. On the cases where both edits
passed (1,178 for a time-course and 272 for a symptom criterion), the wrong label outweighed the time-course criterion in 9 readers, as
before, and the symptom criterion in 3; the correct label, in 8 and 2.
Across the eight readers shown, median influence was similar for self-labels and symptom criteria (3.82 for a wrong label and 3.90 for
a correct one, against 3.77).

\emph{Expression and irrelevant content.} At the standard dose ($A^+$), emotional markers had zero estimated influence in every reader ($I=0.00$).
Inserting the same number of neutral discourse markers produced larger log-odds shifts in every reader. The emotional-marker edits
therefore showed no additional effect beyond the matched insertion control. Evaluative wording had a small influence, below
time-course influence in all ten readers. Every reader was sensitive to an irrelevant sentence. This profile persisted across model
sizes; gpt-oss-120b, the largest reader, had the largest self-label influence.

\subsection{MentalBench}\label{sec:res-mentalbench}
\emph{Self-reported diagnosis and irrelevant content.} \EBA{} substantially reduced the influence of self-labels and irrelevant
sentences (Table~\ref{tab:main}, left).
For Qwen3.8-27B, wrong-label influence fell from 1.62 to 0.04 and irrelevant-sentence influence from 0.93 to 0.05. Influence also fell for the other three
readers, including Gemma-4-12B, which was most sensitive to the wrong label under the single prompt (3.60 to 0.00). Their flip rates reached 12.0\% under the single prompt and all rounded to 0.0\% under \EBA{}. These sentences produced no note in most cases: the record was unchanged in more than 99\% of cases,
and identical records produced identical decisions.

Confidence and the selected diagnosis did not always respond in the same way. Under the single prompt, the wrong-label flip rate
was 12.0\% for Qwen3.5-9B and only 1.1\% for Gemma-4-31B, although influence was higher for
the latter (2.29 against 2.09). The larger reader's selected answer was more stable despite greater influence on its confidence.

\emph{Clinical evidence.} \EBA{} increased sensitivity to criterion evidence. Time-course influence rose in all four readers
(Qwen3.8-27B: 1.55 to 6.63), by a factor of 1.8 to 4.3. Symptom influence rose as well (3.26 to 11.07 for the same reader), and it still exceeded the
time-course influence in every reader. Time-course flip rates also increased to 4.1\% to 5.4\% under \EBA{}, against 1.7\% to 3.4\% under the single prompt. Observed accuracy rose for all four readers, by about 1 to 3 percentage points, with the largest gain
for Gemma-4-12B (0.884 to 0.915). The paired accuracy-difference interval included zero for Gemma-4-31B.

\emph{Baselines.} Self-label influence remained under every baseline. Instructing the model to ignore
the label produced results close to those of the single prompt (Qwen3.8-27B: 1.62 to 1.25). Listing the criteria helped more: the
criteria-guided prompt lowered wrong-label influence and raised time-course influence in every reader, but by less than \EBA{}
(Gemma-4-12B: wrong label 3.60 to 1.82).

The three agentic methods retained wrong-label influence (1.27 to 2.60) and were more sensitive to the irrelevant sentence than the
single prompt. That sentence also appeared in their intermediate text. DSM5AgentFlow, which quotes the patient's words in its rationale, raised the
wrong-label influence of Qwen3.8-27B above the single prompt's (2.60 against 1.62). Two of the three agents also lowered that reader's
accuracy (0.888 and 0.875 against 0.913). In every baseline, the deciding model reads the account.

\begin{figure}[t]
\centering
\includegraphics[width=\columnwidth]{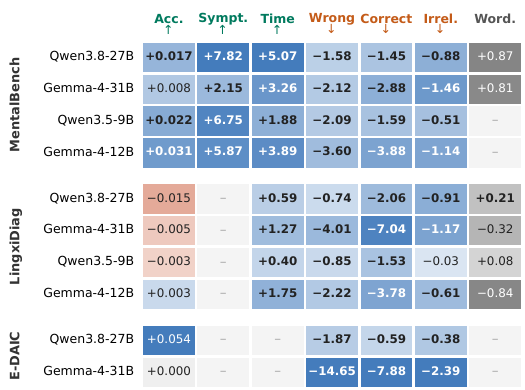}
\caption{\EBA{} minus the single prompt across all metrics and datasets. Blue denotes a change in the arrow's
direction; red denotes the reverse. Bold values have paired 95\% intervals that exclude zero.}
\label{fig:diff}
\end{figure}
\begin{figure}[t]
\centering
\includegraphics[width=\columnwidth]{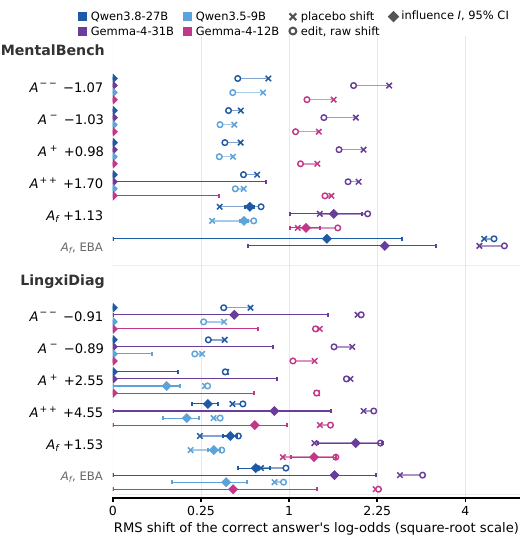}
\caption{Emotional expression on MentalBench and LingxiDiag for four readers. Circles show raw root-mean-square shifts in the correct answer's log-odds
under each expression edit; crosses ($\times$) show the corresponding placebo shifts. Diamonds show influence $I$ with 95\% intervals. The change in
the affect composite is given beside each edit. \EBA{} results are shown for the wording edit, using the two largest readers on MentalBench.}
\label{fig:emotion}
\end{figure}
\emph{Reasoning.} A single prompt with the reasoning budget of \EBA{}'s decision step reached similar accuracy and criterion
influence; for Qwen3.5-9B and Gemma-4-31B, its accuracy was higher. Self-label influence persisted: the wrong-label flip rate fell
(Qwen3.8-27B: 4.7\% to 0.6\%) while influence remained between 1.87 and 3.77. The label still shifted confidence even when the
reasoning model kept its answer. Reasoning also made every reader more sensitive to the irrelevant sentence (Qwen3.8-27B: 0.93
to 3.58). The reduction in these non-clinical influences was specific to \EBA{}'s restricted input.

\input{tables/gpt}
\emph{A hosted reader.} GPT-6.1 Sol returns a letter without probabilities, so Table~\ref{tab:gpt} reports accuracy and flip rates. With
the single prompt, its accuracy was 0.960, and the correct-self-label flip rate was 1.8\%. With
\EBA{} notes, accuracy was similar (0.959). Both self-label flip rates fell below zero, meaning that the labels changed fewer answers than their placebo. The time-criterion
flip rate rose from 3.3\% to 6.4\%.

\subsection{Chinese Consultations and Clinical Interviews}\label{sec:res-replication}
Table~\ref{tab:main} (right) reports the Chinese consultations of LingxiDiag for the four readers, and Table~\ref{tab:edaic} the
clinical interviews of E-DAIC for the two largest.
\input{tables/edaic}
\begin{figure}[t]
\centering
\includegraphics[width=\columnwidth]{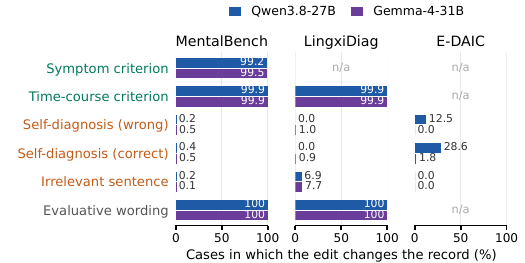}
\caption{Share of available edited inputs whose evidence records differ between versions. Self-diagnosis compares each label version
with its irrelevant-sentence placebo; other rows compare the edit with the original.}
\label{fig:bottleneck}
\end{figure}
\begin{figure*}[t]
\centering
\includegraphics[width=\textwidth]{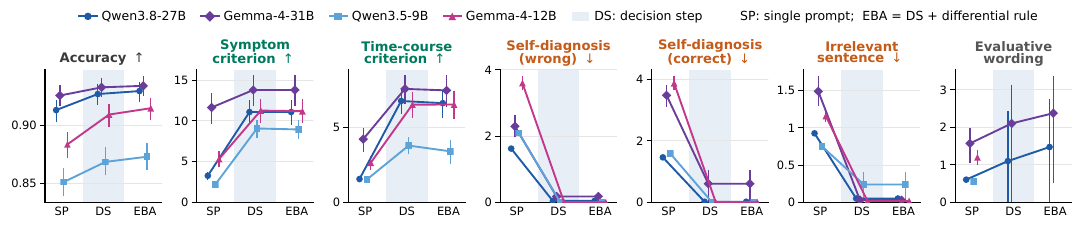}
\caption{Component ablation on MentalBench: single prompt (SP), decision step (DS, shaded) and full \EBA{}, with 95\% intervals.}
\label{fig:ablation}
\end{figure*}

\emph{LingxiDiag.} On the 12-class task, single-prompt accuracy was near 0.5. The correct self-label was the strongest influence
in every reader (1.55 to 7.04), exceeding time-course influence. \EBA{} reduced the influence of both self-labels to near zero in all
four readers ($I \leq 0.03$, every flip rate 0.0\%). It also lowered irrelevant-sentence influence and
raised time-course influence in every reader (Gemma-4-31B: 2.44 to 3.72). Time-course evidence then had the strongest of the four
influences. Accuracy stayed within 1.5 percentage points of the single prompt.

Every baseline retained some self-label influence. The instruction and the criteria-guided prompt yielded zero estimated wrong-label influence only for Qwen3.8-27B,
which stayed sensitive to the correct label, and the criteria-guided prompt lowered accuracy for every reader (by 2.5 to 5.5 percentage points). Reasoning increased dependence on the label in this dataset: it raised the influence of both self-labels and of the irrelevant sentence in every
reader (Gemma-4-31B, correct label: 7.04 to 10.56). The agentic methods kept the self-label influence and
were more sensitive to the irrelevant sentence than the single prompt.

\emph{E-DAIC.} On the 56 official test interviews, Gemma-4-31B was highly sensitive to the self-label under the single prompt: a wrong label
had an influence of 14.65 and a flip rate of 19.6\%. Under \EBA{}, its influence was 0.00 and its flip rate 0.0\%. For
Qwen3.8-27B, wrong-label influence fell from 2.06 (flip rate 25.0\%) to 0.19 (1.8\%). The irrelevant sentence had no
influence under \EBA{} for either reader. The instruction and the criteria-guided prompt lowered the wrong-label influence of
Gemma-4-31B only to 5.32 and 11.11. Reasoning raised it to 18.51 for Gemma-4-31B and from 2.06 to 7.59 for Qwen3.8-27B.
It also increased Qwen3.8-27B's sensitivity to the irrelevant sentence (0.38 to 8.06). The instruction brought the wrong-label flip rate of Gemma-4-31B to 0.0\%, yet its influence of 5.32 shows that the
label still moved its confidence. The residual influence for Qwen3.8-27B under \EBA{} comes from interviews in which the label entered
the notes.

Accuracy under \EBA{} was 0.786 against 0.732 for Qwen3.8-27B and unchanged at 0.714 for
Gemma-4-31B. The accuracy-difference intervals for these 56 participants include zero. Fig.~\ref{fig:diff} summarises the differences between \EBA{} and the single prompt on every metric of the three
datasets.

\begin{figure*}[t]
\centering
\includegraphics[width=\textwidth]{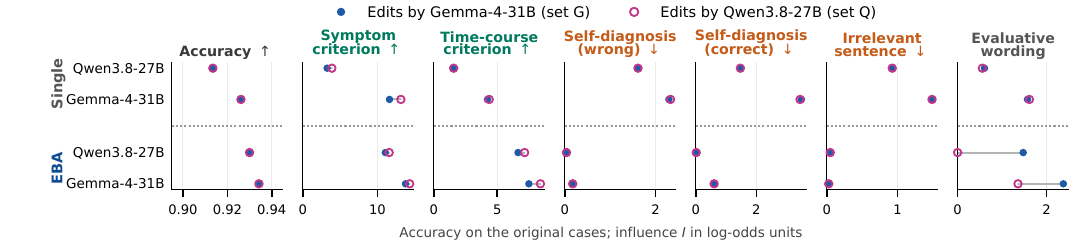}
\caption{Rewriter comparison on MentalBench for the two largest readers. Filled symbols show results for edits written by
Gemma-4-31B (set G); hollow symbols show results for Qwen3.8-27B edits (set Q). Upper rows show the single prompt; lower rows show \EBA{}.}
\label{fig:rewriter}
\end{figure*}
\subsection{Emotional Expression}\label{sec:res-emotion}
Emotional expression communicates distress; we therefore describe its influence without treating it as a performance score.

\emph{Markers.} Emotional markers shifted the log-odds, but their placebos shifted them as much (Fig.~\ref{fig:emotion}). On MentalBench, the placebo shift was
larger than the marker shift at every setting for the two largest readers, so influence was 0.00 throughout. Across the ten readers,
the mean influence over the four settings was 0.00 for nine and 0.07 for Falcon3-7B. The edits removed 1.07 standard deviations of expressed emotion or added up to 1.70. On LingxiDiag, influence was 0.00 at most settings,
and the interval for the largest value (Gemma-4-31B at the double dose) included zero. At the double dose, however, Qwen3.8-27B and
Qwen3.5-9B had small positive influences of 0.29 and 0.18, respectively, with intervals excluding zero.

\emph{Evaluative wording.} On MentalBench, evaluative wording was the only expression edit that moved the two largest readers beyond its
placebo, with influences of 0.60 for Qwen3.8-27B and 1.57 for Gemma-4-31B. On LingxiDiag, the influences were 0.44 and 1.90. The two
edits differ in content: markers add words with no clinical information, whereas stronger evaluations (``unbearable'', ``a nightmare'')
change the words that report a symptom or its consequences.

\emph{Under \EBA{}.} We evaluated \EBA{} on the wording edit. On MentalBench, its influence was 1.47 and 2.38 for the two largest
readers, and the placebo-adjusted flip rate was at most 0.6\%. Evaluative words remained in the notes as part of the reported experience despite instructions to omit them, leaving them accessible
to the deciding model.

\subsection{Ablation and Robustness}\label{sec:res-robust}
\emph{What passes the bottleneck.} Fig.~\ref{fig:bottleneck} shows how often an edit changes the record. Removing a criterion changed it
in more than 99\% of the cases on MentalBench and LingxiDiag. On these datasets, self-label versions differed from their irrelevant-sentence placebos in at most 1.0\% of cases. On E-DAIC, self-labels changed the record for Qwen3.8-27B in 12.5\% (wrong) and 28.6\% (correct) of interviews, and for Gemma-4-31B
in 0\% and 1.8\%. Such changes allow residual influence on E-DAIC. Across the reported readers, 47,174 evaluations had an edited
account with the same record as the original; all received the original decision, as required by the implementation.

\emph{Components of \EBA{}.} Fig.~\ref{fig:ablation} compares the two decision configurations built on the same evidence record. The
decision step, which reads the notes and criterion marks, accounts for the main effects: on its own, it raises accuracy and criterion
influence and suppresses self-label and irrelevant-sentence influence. The differential rule, which applies the manual's threshold
when the two leading candidates share a checklist, added 0.13 to 0.55 percentage points of accuracy.

\emph{Rewriter.} We replaced the main rewriter with Qwen3.8-27B (set Q) and regenerated the model-written edits for the same cases.
Self-labels and irrelevant sentences are written by script and are identical in both sets, so the comparison concerns the criterion and
expression edits. The influence estimates agreed with those on the main edits (set G; Fig.~\ref{fig:rewriter}): Pearson $r=0.995$ across six influence measures for
the ten single-prompt and four \EBA{} readers, including the shared script-written controls. The largest differences were for evaluative wording under \EBA{}. The ordering counts were unchanged except that the correct label outweighed symptom evidence in 5 readers on set G and 4 on set Q. As on set G, \EBA{} increased
time-course influence for every reader. Edits from a reader's own model family gave it no advantage.

\emph{Label set.} On the 2-class LingxiDiag task, \EBA{} reduced both self-label influences to zero for all four readers ($I = 0.00$), raised the
criterion influence for every reader and raised accuracy for three.

\subsection{Clinician Evaluation}\label{sec:res-clinician}
\input{tables/clinician}
Both psychiatrists judged most evidence notes accurate (Table~\ref{tab:clinician}). They rated more than 90\% of MentalBench notes
accurate and about 1\% of all notes wrong. Across both datasets, major omissions occurred in at most 8.8\% of records. Agreement on note ratings was 91.2\%;
the concentration of ratings in the accurate category resulted in a lower $\kappa$. Diagnosis names entered the records in two ways. In
three LingxiDiag consultations, both psychiatrists found disease names that came from the doctor's question and were recorded with the
patient's denial, such as having no family member with depression; the extraction instructions exclude such denied labels. In three
MentalBench records, one psychiatrist found that the temporal relations described an episode as manic or hypomanic, a term the account did not use.

Agreement between the note-based criteria check and the psychiatrists' judgements from the full account was similar to agreement
between the psychiatrists ($\kappa$ of 0.68 and 0.78 against 0.79).

The psychiatrists judged that most criterion removals removed all evidence of the target criterion and that 92.5\% of placebos
left it untouched. They agreed on 92.5\% of these judgements. Both also identified changes to other clinical information beyond those recorded by the fact check. In placebos this was mostly occupational and situational context; in
removals it was often a neighbouring symptom, stressor or statement of insight deleted together with the criterion. Placebo subtraction
is intended to account for editing effects, but observing such changes in both versions does not establish that their effects cancel.
Criterion influence includes the target criterion and other
information deleted with it.

\section{Discussion}\label{sec:discussion}
The audit shows what a diagnosis rests on, which accuracy does not. All ten readers responded more to which symptoms were present than
to how long they had lasted, and a diagnosis named by the patient moved most of them more than a time-course criterion did, whether
the name was correct or wrong.

\emph{Clinical implications.} Duration, onset and course separate disorders that share symptoms: the same psychotic symptoms indicate
brief psychotic disorder, schizophreniform disorder or schizophrenia depending on how long they have lasted~\cite{dsm5}. A reader with
weak time-course sensitivity is least dependable for these distinctions. Many patients arrive with a diagnosis they found
online~\cite{selfdx1,selfdx2}, and a symptom checker or triage assistant receives it as part of the account. Because the
readers moved towards whichever diagnosis the patient named, such a system returns the patient's own belief as if it were an
independent assessment: it reinforces a wrong self-diagnosis, and its agreement with a correct one is not evidence. Standard-dose
emotional markers had no detectable influence once editing was controlled, and evaluative wording a small one.

\emph{Implications for evaluation.} Accuracy on accounts that contain the patient's own label partly measures agreement with the
patient. Perturbation tests without a matched placebo credit the edited information with the effect of editing itself; in our data,
placebos accounted for much of the shift under emotional edits. Reporting placebo-subtracted influence beside accuracy, with criterion
removal as the reference, states how much a non-clinical influence weighs against the evidence a diagnosis should rest on. The audit
needs only answer probabilities, or the answers alone for flip rates, so it can be run on a model before deployment.

\emph{Implications for system design.} Instructions, criteria lists and the agent baselines left the full account in front of the
deciding model, and all retained self-label influence; reasoning raised it on the consultations and interviews. Restricting the input
reduced it across model families, in two languages and for a hosted reader given \EBA{}'s notes. Information that should not affect a
diagnosis is more reliably withheld from the deciding model than prohibited by instruction. The record also makes each decision
checkable: every note points to its source sentence and every criterion mark cites its notes, so a clinician can verify the basis of a
diagnosis against the patient's words instead of relying on a generated rationale. Errors can be traced to a step in the same way:
the psychiatrists found that diagnosis names entered the records through doctors' questions recorded with the patient's denial and
through episode names written by the temporal relations, and each can be corrected where it arises. A single prompt with the same
reasoning budget matched \EBA{}'s accuracy and criterion influence on MentalBench but kept the self-label influence, so reasoning
alone does not remove it.

\emph{Limitations.} MentalBench and LingxiDiag are synthetic, E-DAIC is a screening task with 56 test interviews, and every task
offers candidate diagnoses as options, unlike an open clinical assessment. The accuracy gain on MentalBench did not extend to the
other two datasets, where the paired intervals included zero. Non-clinical information that extraction admitted to the record still
affected the decision, as with the self-labels in some interviews. The psychiatrists reviewed samples of one reader's records.
Further work should adapt the extraction instructions to interview language and test the records with clinicians on clinical data.

%% file: tables/gpt.tex
\begin{table}[t]
\centering
\caption{GPT-6.1 Sol on 1,000 MentalBench accounts. Accuracy and placebo-adjusted flip rates (\%) for the single prompt and \EBA{} notes; the irrelevant-sentence rate is raw. $\Delta$ is notes minus single prompt, with flip-rate differences in percentage points.}
\label{tab:gpt}
\setlength{\tabcolsep}{3pt}
\scriptsize
\begin{tabular*}{\columnwidth}{@{\extracolsep{\fill}}lcccccc@{}}
\toprule
Condition & Acc.\ $\uparrow$ & Symptom $\uparrow$ & Time $\uparrow$ & Wrong $\downarrow$ & Correct $\downarrow$ & Irrel.\ $\downarrow$ \\
\midrule
Single prompt & 0.960 & 11.1 & 3.3 & 0.6 & 1.8 & 0.4 \\
\EBA{} notes & 0.959 & 13.3 & 6.4 & $-$0.2 & $-$0.1 & 0.7 \\
\midrule
$\Delta$ & $-$0.001 & +2.2 & +3.1 & $-$0.9 & $-$1.9 & +0.3 \\
\bottomrule
\end{tabular*}
\end{table}

%% file: tables/edaic.tex
\begin{table}[t]
\centering
\caption{Accuracy and influence $I$ on the official E-DAIC test split, as in Table~\ref{tab:main}. Placebo-adjusted flip rates (\%) are in parentheses; irrelevant-sentence influence and flip rate are raw. Bold and underlined values denote the best and second-best results within each reader.}
\label{tab:edaic}
\setlength{\tabcolsep}{1.6pt}
\renewcommand{\arraystretch}{1.04}
\scriptsize
\begin{tabular*}{\columnwidth}{@{\extracolsep{\fill}}l cccc@{}}
\toprule
Reader / method & Acc. $\uparrow$ & Wrong $\downarrow$ & Correct $\downarrow$ & Irrel. $\downarrow$ \\
\midrule
\rowcolor{edgroup}\multicolumn{5}{@{}l}{\textbf{Qwen3.8-27B}} \\
\quad Single prompt & 0.732 & 2.06 {\scriptsize (25.0)} & 0.80 {\scriptsize (8.9)} & 0.38 {\scriptsize (3.6)} \\
\quad Instruction & 0.750 & \underline{1.04} {\scriptsize (1.8)} & 0.57 {\scriptsize (0.0)} & 0.48 {\scriptsize (1.8)} \\
\quad Criteria-guided & \underline{0.768} & 1.67 {\scriptsize (0.0)} & \underline{0.55} {\scriptsize (0.0)} & \underline{0.28} {\scriptsize (1.8)} \\
\quad Reasoning & 0.714 & 7.59 {\scriptsize (16.1)} & 4.84 {\scriptsize (5.4)} & 8.06 {\scriptsize (12.5)} \\
\quad \textbf{EBA (ours)} & \textbf{0.786} & \textbf{0.19} {\scriptsize (1.8)} & \textbf{0.22} {\scriptsize (1.8)} & \textbf{0.00} {\scriptsize (0.0)} \\
\rowcolor{edgroup}\multicolumn{5}{@{}l}{\textbf{Gemma-4-31B}} \\
\quad Single prompt & \underline{0.714} & 14.65 {\scriptsize (19.6)} & 8.05 {\scriptsize (5.4)} & 2.39 {\scriptsize (1.8)} \\
\quad Instruction & \textbf{0.732} & \underline{5.32} {\scriptsize (0.0)} & \underline{2.50} {\scriptsize (0.0)} & \underline{1.20} {\scriptsize (1.8)} \\
\quad Criteria-guided & \underline{0.714} & 11.11 {\scriptsize (10.7)} & 7.88 {\scriptsize (10.7)} & 1.39 {\scriptsize (0.0)} \\
\quad Reasoning & \textbf{0.732} & 18.51 {\scriptsize (16.1)} & 15.65 {\scriptsize (12.5)} & 5.68 {\scriptsize (1.8)} \\
\quad \textbf{EBA (ours)} & \underline{0.714} & \textbf{0.00} {\scriptsize (0.0)} & \textbf{0.18} {\scriptsize (0.0)} & \textbf{0.00} {\scriptsize (0.0)} \\
\bottomrule
\end{tabular*}
\end{table}

%% file: tables/clinician.tex
\begin{table}[t]
\centering
\caption{Evaluation of \EBA{} (Qwen3.8-27B) by two psychiatrists. Values are percentages (\%) except for Cohen's $\kappa$. Note and record statistics pool both datasets unless named; criterion marks and edits use MentalBench.}
\label{tab:clinician}
\setlength{\tabcolsep}{1.6pt}
\renewcommand{\arraystretch}{1.04}
\scriptsize
\begin{tabular*}{\columnwidth}{@{\extracolsep{\fill}}l cc@{}}
\toprule
 & Psychiatrist 1 & Psychiatrist 2 \\
\midrule
\rowcolor{edgroup}\multicolumn{3}{@{}l}{Evidence notes and records} \\
\quad Accurate notes, MentalBench $\uparrow$ & 91.2 & 94.2 \\
\quad Accurate notes, LingxiDiag $\uparrow$ & 83.6 & 96.6 \\
\quad Wrong notes $\downarrow$ & 1.1 & 1.2 \\
\quad Records with a major omission $\downarrow$ & 8.8 & 5.0 \\
\quad Records with a diagnosis name $\downarrow$ & 7.5 & 3.8 \\
\rowcolor{edgroup}\multicolumn{3}{@{}l}{Criterion marks} \\
\quad Agreement with \EBA{} $\uparrow$ & 83.2 & 88.8 \\
\quad Cohen's $\kappa$ with \EBA{} $\uparrow$ & 0.68 & 0.78 \\
\rowcolor{edgroup}\multicolumn{3}{@{}l}{Edits} \\
\quad Removals: all evidence removed $\uparrow$ & 90.0 & 100.0 \\
\quad Placebos: criterion untouched $\uparrow$ & 92.5 & 92.5 \\
\quad Removals: other information changed & 50.0 & 25.0 \\
\quad Placebos: other information changed & 65.0 & 22.5 \\
\rowcolor{edgroup}\multicolumn{3}{@{}l}{Agreement between psychiatrists: $\kappa$ (\%)} \\
\quad Note ratings & \multicolumn{2}{c}{0.42 (91.2)} \\
\quad Criterion marks & \multicolumn{2}{c}{0.79 (89.3)} \\
\quad Edit judgements & \multicolumn{2}{c}{0.87 (92.5)} \\
\bottomrule
\end{tabular*}
\end{table}

%% file: sections/conclusion.tex
\section{Conclusion}\label{sec:conclusion}
This paper presented a placebo-controlled audit that measures, on one scale, how much clinical evidence and non-clinical information
move an LLM's psychiatric diagnosis. Across ten readers, the diagnosis depended more on which symptoms were reported than on how long
they had lasted. A diagnosis named by the patient often outweighed an individual criterion, whereas emotional expression had little
influence once the effect of editing was removed. The self-label influence persisted under instructions, criteria lists
and existing diagnostic agents, whose deciding models still read the whole account.

The Evidence-Bottleneck Agent addresses this at the input: its deciding model reads only an evidence record built from notes that are
extracted sentence by sentence and linked to their sources. In benchmark narratives, Chinese consultations and clinical interviews,
this reduced the influence of self-reported diagnoses and irrelevant sentences; on the main benchmark it also increased time-course
sensitivity and accuracy. Two psychiatrists judged most notes accurate and the criterion marks consistent with their own. Restricting
what the deciding model reads was therefore more effective than instructing it what to ignore, and the resulting record lets
clinicians check what a diagnosis rests on. Future work will adapt the extraction to interview language and evaluate the agent with
clinicians on clinical records.